\documentclass[pdflatex,sn-mathphys-ay]{sn-jnl}

\usepackage{graphicx}
\usepackage{multirow}
\usepackage{amsmath,amssymb,amsfonts}
\usepackage{amsthm}
\usepackage{mathrsfs}
\usepackage[title]{appendix}
\usepackage{xcolor}
\usepackage{textcomp}
\usepackage{manyfoot}
\usepackage{booktabs}
\usepackage{algorithm}
\usepackage{algorithmicx}
\usepackage{algpseudocode}
\usepackage{listings}
\usepackage{bm}
\usepackage{CJKutf8}
\usepackage{algorithm}
\usepackage{algpseudocode}
\usepackage{rotating}
\usepackage{amsfonts,amsthm}
\usepackage{placeins}
\theoremstyle{thmstyleone}
\newtheorem{thm}{Theorem}
\newtheorem{dfn}{Definition}

\algrenewcommand\algorithmicrequire{\textbf{Input:}}
\algrenewcommand\algorithmicensure{\textbf{Output:}}
\theoremstyle{thmstyleone}

\theoremstyle{thmstyletwo}

\theoremstyle{thmstylethree}

\begin{document}

\title[Article Title]{VESPER: Variable-Specific Regularization for Enhancing Predictive Performance in Tabular Deep Learning}

\author*[1]{\fnm{Masahiro} \sur{Yamamoto}}\email{Masahiro.A.Yamamoto@sony.com}

\author*[1]{\fnm{Takashi} \sur{Isozaki}}\email{Takashi.Isozaki@sony.com}

\affil[1]{\orgname{Sony Computer Science Laboratories, Inc.}, \orgaddress{\street{3-14-13 Higashigotanda}, \city{Shinagawa-ku}, \postcode{141-0022}, \state{Tokyo}, \country{Japan}}}

\abstract{Deep learning (DL) models for tabular data have been actively developed, and multilayer perceptron (MLP)-based models have shown promising results on many benchmark datasets. However, MLP-based models tend to overfit on data containing many features that are weakly correlated with target variables, and existing uniform regularization methods such as weight decay often have limited effect. To address this issue, we propose VESPER, a framework that performs adaptive regularization in accordance with characteristics of input variables. VESPER employs a hybrid approach that incorporates analytical results derived from external models such as gradient boosting machines and structural causal models.
Unlike hard feature selection, VESPER does not remove features but instead suppresses the adverse effects of noise through appropriate regularization. In experiments using 46 diverse benchmark datasets, the VESPER-DL-models outperformed both state-of-the-art tabular DL (TDL) and gradient boosting models. Furthermore, additional experiments and analyses revealed that VESPER is particularly effective in challenging settings such as high-dimensional data, small-sample-size data, and noisy data. Finally, we found that VESPER offers better predictive performance than feature selection, as intended, and we provide insights into the relationships between datasets and external methods.
}


\maketitle
\section{Introduction}
Prediction tasks using tabular data are needed in manufacturing, finance, healthcare, and various other industries. In this domain, gradient-boosted decision trees (GBDT)~\citep{GBM} have been widely used. Recently, however, some studies have shown that deep learning (DL) models now perform comparably to and in some cases better than GBDT thanks to advances in tuning methods and architectures~\citep{ft-transformer,WhenNNoutperformGBDT23,tabr,tabm}. Since DL is a powerful method for image, speech, and natural language processing, it is reasonable to explore its use for tabular data, particularly from the perspective of multimodal integration.

In tabular DL (TDL), multilayer perceptrons (MLPs) have been widely used as a basic baseline. Subsequently, neural network architectures suitable for tabular data have been researched. While the ResNet model~\citep{ft-transformer}, a variant of MLP with residual connections, is still considered one of the most powerful baselines, attention-based models such as AutoInt~\citep{autoint}, FT-Transformer~\citep{ft-transformer}, SAINT~\citep{saint2021}, and TabNet~\citep{tabnet} have also been developed for tabular data. Furthermore, several models have been proposed in recent years  from different perspectives, including TabR~\citep{tabr}, which utilizes information from neighboring examples; TabPFN~\citep{tabpfn}, which performs in-context prediction using a pre-trained Transformer; RealMLP~\citep{realmlp}, which pre-designs preprocessing, regularization, training settings, and default hyperparameters; and TabM~\citep{tabm}, which performs parameter-efficient ensemble learning. Efforts to improve performance are also being pursued from various angles.

In parallel with these advances in model development, evaluation benchmarks for tabular data are also being developed. Conventional benchmarks have often featured relatively small datasets or randomly split data, leading to concerns regarding quality and configuration. In contrast, TabReD~\citep{tabred} targets tabular data that closely resembles real-world operations and enables methods to be evaluated under more realistic conditions by performing time-series-based train/validation/test splits. Furthermore, TabArena~\citep{tabarena} has been proposed as a “living benchmark” that continuously manages many real-world datasets and models, providing a platform for more comprehensively and reproducibly comparing machine learning methods on tabular data. Notably, modern MLP-based models such as TabM~\citep{tabm} have shown promising results on these benchmarks and are powerful approaches for TDL.

However, MLP-based models have been found to be prone to overfitting on datasets containing many features that are weakly correlated with target variables~\citep{why}. Since regularization methods such as weight decay~\citep{wd} penalize all weights uniformly, they are agnostic to feature properties and may be insufficient to mitigate this overfitting. On the other hand, there are methods for non-uniform regularization such as Adaptive Lasso~\citep{adaptivelasso} and LassoNet~\citep{lassonet}, but they primarily aim at feature selection and model sparsification. Therefore, the potential of non-uniform regularization explicitly designed to enhance the predictive performance of modern TDL models remains underexplored. In particular, these methods often determine the regularization strength on the basis of internal model statistics. Considering that MLP-based models themselves are prone to overfitting, their estimation may be affected by overfitting.

To address the problem of overfitting that occurs when noise features or features with weak contributions are present, feature selection can be considered. Feature selection aims to suppress overfitting and improve predictive performance by removing features from the input that are judged to be useless for prediction~\citep{guyon2003}. However, in tabular data, many weak features may contain supplementary information or contribute to predictions through interactions with other features. Therefore, completely removing features judged to be of low rank risks eliminating not only noise but also useful information. Consequently, from the perspective of improving predictive performance, feature selection is not always optimal; for this reason, we have chosen a different approach.

In this study, we propose a novel method named \textbf{V}ariabl\textbf{e}-\textbf{Spe}cific \textbf{R}egularization (VESPER) to improve predictive performance by non-uniform regularization. 
VESPER is a hybrid approach that incorporates a different perspective from the learning strategy of TDL models by determining the regularization strength on the basis of external methods.\\

\noindent\textbf{Main contributions.} Our contributions in this work are as follows:
\begin{itemize}
\item We propose VESPER, a regularization framework for MLP-based tabular models that controls the weights of TDL models using feature-level information obtained from external methods. 
\item We demonstrate that VESPER improves the performance of MLP-based tabular models in experiments using 46 benchmark datasets. Furthermore, we experimentally show that the performance gains from VESPER are particularly pronounced under challenging conditions such as high-dimensional data, small-sample-size data, and noisy data. 
\item We demonstrate that VESPER effectively improves predictive performance over hard feature selection.
\item VESPER is a hybrid approach that leverages external models, such as GBDTs and causal models. We experimentally show that the causality-based approach tends to be more effective on time-ordered split datasets.

\end{itemize}
\section{Related work}
\subsection{Tabular deep learning models and benchmarks}
Various TDL models have been proposed and evaluated on various datasets. The ResNet-style model~\citep{ft-transformer} uses an MLP as its backbone and introduces a residual connection in which the original input is added to the result of a nonlinear transformation of the input in each block. FT-Transformer (FT-T)~\citep{ft-transformer} embeds each feature as a token and learns the dependencies between features by updating the representation of each feature on the basis of its relationship with other features through an attention mechanism~\citep{attention2017}. TabR~\citep{tabr} references neighboring samples on the basis of the feature representation of the target sample and utilizes that information for prediction. TabPFN~\citep{tabpfn} uses a pre-trained model on a large amount of synthetic tabular data to make predictions on new datasets without needing additional training. TabM~\citep{tabm} is an MLP-based model that efficiently integrates multiple predictors within a single network, achieving an ensemble-like effect at a low computational cost.

Previously, datasets from UCI and OpenML~\citep{openml} were used for evaluation. However, recent studies have pointed out issues such as data quality and proposed new benchmarks like TabReD~\citep{tabred} and TabArena~\citep{tabarena}. The latest MLP-based models have been reported to perform highly on these benchmarks. In particular, TabM has been shown to be highly competitive on TabReD, which is designed to reflect real-world scenarios. However, MLP-based models have been found to be vulnerable to uninformative features~\citep{why}, and this property is considered a common challenge for TDL models with MLPs as the backbone.

\subsection{Feature selection}
Feature selection aims to suppress overfitting and improve prediction performance by extracting a set of features useful for prediction; representative methods are broadly categorized into filter, wrapper, and embedded methods~\citep{guyon2003}. Filter methods select features on the basis of scores calculated independently of the model being trained, such as correlation coefficients, mutual information, and feature importance. Wrapper methods evaluate features on the basis of the performance of the final prediction model while varying the set of features~\citep{wrapper}. Embedded methods incorporate feature selection mechanisms into the model training process. In recent years, feature selection in neural networks has also been researched, leading to the proposal of methods that simultaneously perform input feature selection and nonlinear prediction~\citep{lassonet}, as well as benchmarks that evaluate feature selection methods on the basis of final prediction performance~\citep{deepfs2023}.

However, even low-ranking features may contain weak but useful signals, so removing features is not always effective. The focus of this research is not on what features to select but on whether prediction performance can be improved by suppressing the influence of weakly contributing features while retaining them. In other words, VESPER is not a feature selection method but rather a regularization method designed to achieve soft suppression, in contrast to hard feature selection.

\subsection{Regularization methods}
\label{sec-reg}
Regularization methods for DL models have been proposed such as weight decay~\citep{wd}, dropout~\citep{dropout}, batch normalization~\citep{batchnormalization}, snapshot ensemble~\citep{snapshot}, and data augmentation~\citep{mixup,cutout,cutmix}, and MLPs have been shown to outperform complex DL models when these regularization methods are combined appropriately~\citep{welltuned}. Our proposed regularization method is not intended to replace these existing methods, but to complement them.

Although the above methods are uniform regularization methods that do not depend on the data structure, there are non-uniform regularization methods that consider the data structure. Adaptive Lasso~\citep{adaptivelasso} weights the L1 penalty on the basis of the estimated multiple regression coefficients, and Group Lasso~\citep{grouplasso} applies regularization to groups of variables. Furthermore, there are methods applying these concepts to DL such as LassoNet~\citep{lassonet} and Deep Analytic Neural Network~\citep{dan}. However, most of these existing methods mainly aim at feature selection and model sparsification. While they are useful from the perspectives of model compression and interpretability, emphasizing sparsity may degrade predictive performance. In addition, these studies typically rely on internal statistics to determine regularization strength, which may introduce bias. In contrast, we propose an approach to determine the regularization target by external methods to enhance predictive performance.

\subsection{Utilization of external methods in tabular deep learning}
From the viewpoint of utilizing external methods, some studies have fused GBDT and TDL. These include methods that augment the input features of TDL by leaf node information of GBDT~\citep{deepgbm,deeptlf}, as well as methods that improve TDL architectures~\citep{teamup}. The use of large language models (LLMs) has also advanced, such as prediction by converting tabular data into text~\citep{tabllm}, high-quality synthetic data generation~\citep{LLM_gen}, and utilization of LLM latent representations~\citep{latte}. In these existing studies, external methods are used for feature engineering, data augmentation, and architecture improvement. On the other hand, our study uses external methods to determine regularization strength, which is different from the existing studies. Therefore, our method complements these approaches and can be used with them.

In addition, some studies have combined structural causal models and TDL, among which causal regularization~\citep{causal-reg} and CASTLE~\citep{castle} are particularly relevant to our study. The causal regularization focuses on improving the causal interpretability of models by imposing regularization using scores obtained from a causal detector trained on external synthetic data. CASTLE employs an architecture with sub-networks for each variable that jointly optimizes losses of reconstruction, prediction, and causal structures. When applying CASTLE to other TDL models, architectural modifications are required, and the computational cost of the reconstruction loss increases as the dimensionality of the features increases. In contrast, our method is able to be introduced into existing models without altering architectures and with small computational overhead.

\section{Methodology}
\subsection{Overview}
In DL, an important issue is to balance weights corresponding to important and unimportant variables while suppressing the influence of noisy information. In the fields of statistical learning and sparse modeling, Group Lasso~\citep{grouplasso} and Adaptive Lasso~\citep{adaptivelasso} are well known as such variable-selective regularization approaches; however, their application to improving the predictive performance of TDL models remains underexplored. Nevertheless, controlling weights in accordance with the properties of features is a promising approach to suppress overfitting. We focus on this direction and propose a new regularization method, VESPER --- \textbf{V}ariabl\textbf{e}-\textbf{Spe}cific \textbf{R}egularization.

We adopt a hybrid approach in which important and unimportant variables are identified by an external method before learning TDL models. Most adaptive regularization methods estimate regularization strength from internal model statistics, but the estimation itself may be affected by learning bias. In contrast, introducing an external method with a different learning strategy from TDL models can be expected to regularize from a complementary viewpoint to TDL models.

The basic learning steps are as follows. Independent of the learning of TDL models, we identify important and unimportant feature groups for a task using specific criteria. We define the unimportant feature groups as Weakly Contributing Features (WCFs). There are various methods for this feature identification, such as correlation coefficient, mutual information, feature importance~\citep{GBM} based on GBDT, and causal discovery~\citep{PearlCausality} based on structural causal models. Then, we add a penalty term related to the weights of these WCFs to the loss function. This new regularization term is expected to reduce the risk of overfitting on unimportant variables.

\subsection{Problem formulation}
\label{sec-pre}
Consider a general supervised learning task on tabular data. Let the input features be $\bm{X} \in \mathbb{R}^{n \times d}$ (where $n$ is the sample size, and $d$ is the number of features) and the target be $\bm{y}\in\mathcal{Y}^n$. Here, $\mathcal{Y}$ represents $\mathbb{R}$ for regression tasks or a set of class labels for classification tasks. We denote the output of the model for $\bm{X}$ as $f(\bm{X}; \Theta)$, where $\Theta$ is the set of all neural network parameters. The empirical loss on the training data is defined as $\mathcal{L}_{\text{task}}(f(\bm{X}; \Theta), \bm{y})$. In this study, we specifically focus on the weight matrix of the first hidden layer, $\bm{W}^{(1)} \in \mathbb{R}^{h \times d}$ (where $h$ is the hidden dimension), as the primary target for VESPER. We define $\bm{w}^{(1)}_j \in \mathbb{R}^h$ as the weight vector corresponding to the $j$-th column of $\bm{W}^{(1)}$, associated with the $j$-th input feature. In VESPER, regularization is imposed on this $\bm{W}^{(1)}$, and the regularization term is defined as $\mathcal{L}_{\text{V}}(\bm{W}^{(1)})$.

\subsection{Variable-Specific Regularization (VESPER)}
\label{step2}
First, a binary mask vector $\bm{m} \in \{0, 1\}^d$ is constructed by using an external method to determine the features to which regularization is applied. Here, $m_j=1$ and $m_j=0$ mean that the weight corresponding to the $j$-th feature is and is not penalized, respectively. In this study, we investigate methods to construct $\bm{m}$ using GBDT-based feature importance and causal discovery. The details are described in Sec.~\ref{step1}.

The regularization term $\mathcal{L}_{\text{V}} (\bm{W}^{(1)})$ of VESPER is defined by using the mask vector $\bm{m}$ as follows:
\begin{equation}
 \mathcal{L}_{\text{V}}(\bm{W}^{(1)}) = \sum_{j=1}^{d} m_j \|\bm{w}^{(1)}_j\|_2^2,
 \label{eq-VESPER_unified}
\end{equation}
where $\|\cdot\|_2^2$ denotes the squared $L_2$ norm. By the definition of the mask vector $\bm{m}$, $m_j$ equals $1$ only for features to be penalized and $0$ otherwise. As a result, only weights connected to features considered as WCFs ($m_j=1$) are penalized.

\begin{figure}
 \centering
 \includegraphics[width=1.0\linewidth]{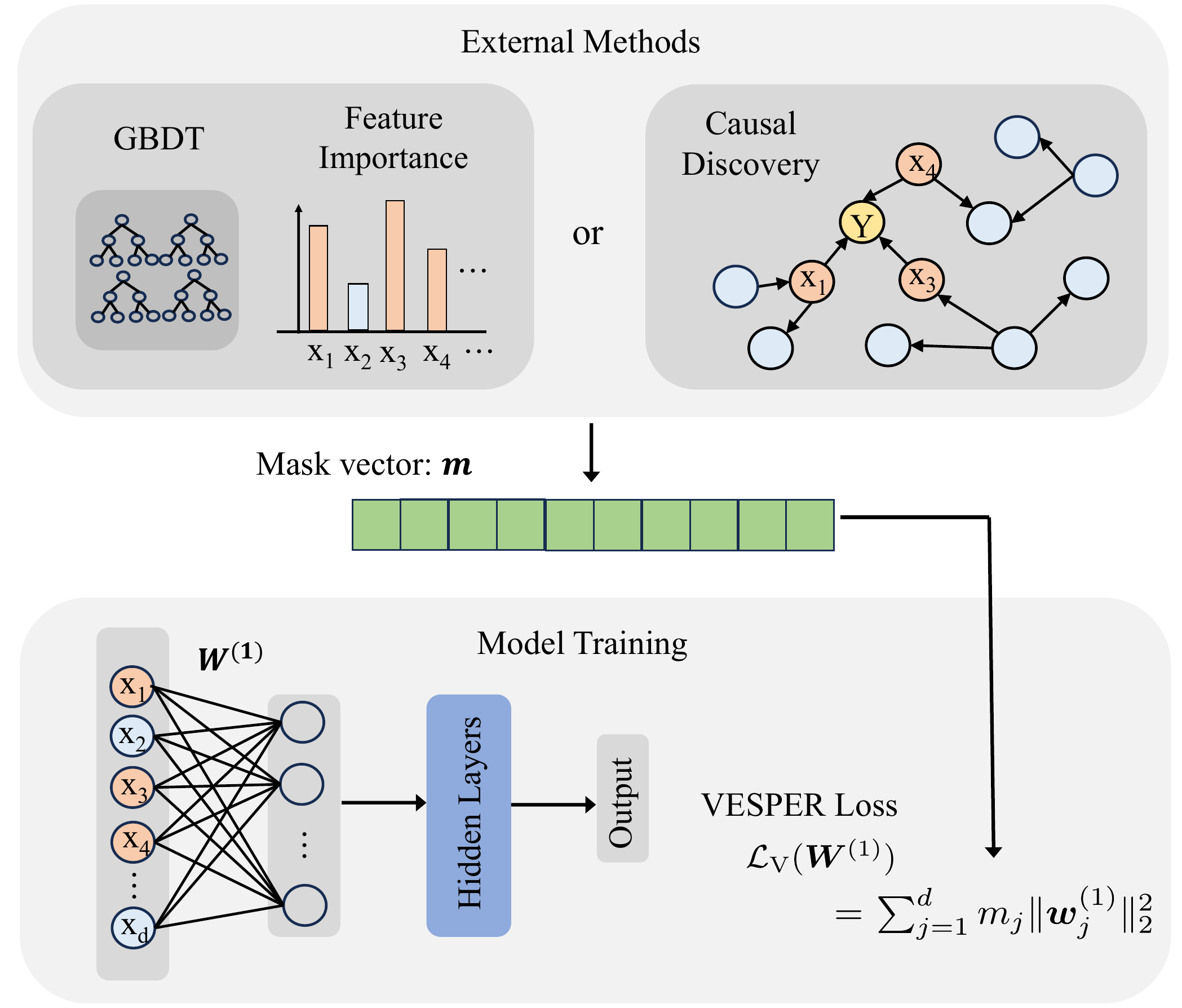}
\caption {Overview of the proposed method, VESPER. The regularization strength for the first-layer weights $\bm{W}^{(1)}$ is changed for each feature by using a mask vector $\bm{m}$ constructed by an external method.}
 \label{fig-overview}
\end{figure}

The total loss function $\mathcal{L}_{\text{total}}(\Theta)$ is formulated as the sum of the task-specific loss $\mathcal{L}_{\text{task}}(f(\bm{X}; \Theta), \bm{y})$ and the VESPER regularization term:
\begin{equation}
 \mathcal{L}_{\text{total}}(\Theta) = \mathcal{L}_{\text{task}}(f(\bm{X}; \Theta), \bm{y}) + \lambda_V \mathcal{L}_{\text{V}}(\bm{W}^{(1)}),
 \label{eq-total_loss}
\end{equation}
where $\lambda_V$ is a hyperparameter controlling the strength of the proposed regularization. Figure~\ref{fig-overview} shows an overview of the proposed method, and Algorithm~\ref{alg:vesper} outlines its training procedure.

\noindent\textbf{Motivation for regularizing input-layer connections.} In this study, we apply regularization to the connection weights between the input layer and the first layer. Generally, since information from multiple features is mixed in the hidden layers and subsequent layers of a neural network, feature-level information is difficult to directly map to the hidden layers and beyond. On the other hand, the connections between the input layer and the first layer clearly retain the correspondence with the original features. Therefore, applying feature-specific regularization to these weights is considered to be structurally simple and effective.

\noindent\textbf{Difference from hard feature selection.} VESPER differs from hard feature selection. Hard feature selection commonly removes low-ranking features completely from the input and performs prediction using only the remaining set of features. In contrast, VESPER does not remove features; instead, it retains all features while suppressing only the influence of input layer connections corresponding to features that contribute weakly. This design allows us to reduce excessive dependencies without completely losing auxiliary features that may be weak but potentially useful or features that are meaningful within interactions. Therefore, we believe that VESPER is more suitable than hard feature selection for improving predictive performance.

\noindent\textbf{Time complexity.} The computational complexity per epoch of the model training with VESPER is comparable to that of the baseline model. This is because the computational cost of the regularization term in VESPER is negligible compared to the complexity of the matrix operations performed by the baseline model and does not change the order of the total complexity. In addition, the execution of the external model for constructing the mask vector is performed only once in advance and is independent of the training of the model. Although the complexity of the external model depends on the implementation and parameters, it is not a bottleneck if it is small compared to the training time of the whole TDL model. 

\begin{algorithm}[t]
\caption{Training procedure of VESPER}
\label{alg:vesper}
\begin{algorithmic}[1]
\Require Training data $\mathcal{S}$, the output of a neural network model $f(\bm{X}; \Theta)$, hyperparameter of VESPER $\lambda_{\mathrm{V}}$, the set of WCFs identified by an external method $\mathcal{I}_{\text{WCFs}}$
\Ensure Trained parameters $\Theta$
\State Construct a binary penalty mask $\mathbf{m}$ by
\Statex \hspace{\algorithmicindent}
$\displaystyle
m_j =
\begin{cases}
    0, & j \in \mathcal{I}_{\text{WCFs}}, \\
    1, & \text{otherwise}
\end{cases}
$
\State Initialize $\Theta$
\For{each training epoch}
    \For{each mini-batch $\mathcal{B}\subset\mathcal{S}$}
        \State Compute $\mathcal{L}_{\text{task}}(f(\bm{X}; \Theta), \bm{y})$ on $\mathcal{B}$
        \State Compute $\mathcal{L}_{\text{V}}(\bm{W}^{(1)})$ using Eq. (\ref{eq-VESPER_unified})
        \State Update $\Theta$ using $\mathcal{L}_{\text{total}}(\Theta)$ expressed by Eq. (\ref{eq-total_loss})
    \EndFor
\EndFor
\State \Return $\Theta$
\end{algorithmic}
\end{algorithm}

\subsection {Interpretation of VESPER from the viewpoint of Rademacher complexity}
\label{theory}
In this section, we discuss how VESPER can contribute to reducing model complexity from the viewpoint of Rademacher complexity~\citep{rademacher_book} by using the existing generalization bound. Consider training data $\mathcal{S}$ of size $n$ generated i.i.d. from an unknown data distribution $\mathcal{D}$. Under assumptions such as Lipschitz continuity of the loss function, the generalization error $R_{\mathcal{D}}(f)$ of the model $f\in\mathcal{F}$ obtained by training can be bounded from above with high probability by using the empirical error $\hat{R}_{\mathcal{S}}(f)$ and the empirical Rademacher complexity $\hat{\mathfrak{R}}_{\mathcal{S}}(\mathcal{F})$ as the main terms~\citep{rademacher_book}. 
In particular, for a ReLU neural network with depth $L_d$, the complexity term can be bounded, under standard assumptions such as bounded inputs, as follows \citep{golowich}:
\begin{equation}
\hat{\mathfrak{R}}_{\mathcal{S}}(\mathcal{F})
\le
\tilde{\mathcal{O}}\!\left(
\frac{1}{\sqrt{n}}
\prod_{l=1}^{L_d}\|\bm{W}^{(l)}\|_F
\right),
\end{equation}
where $\bm{W}^{(l)}$ denotes the weight matrix of the $l$-th layer.
VESPER selectively imposes a regularization penalty on the first-layer weight $\bm{W}^{(1)}$ corresponding to a specific feature based on the mask vector, which can suppress the weight norm and may reduce the upper bound of the overall model complexity. However, whether the generalization error is improved or not requires both the empirical error term and the complexity term to be evaluated. From these discussions, VESPER seems to be especially effective in the following two settings. 

\begin{itemize}
\item \textbf{Limited data.} Since the complexity term is proportional to $1/\sqrt{n}$, the smaller the sample size $n$, the larger the relative contribution of the complexity term; thus, reducing weight norms can be particularly beneficial in limited-data settings. 
\item \textbf{When the number of weakly correlated features is large.} When there are many features with little relation to the target variable, the model may fit such relations, and the weight norm can become large. However, VESPER can reduce first-layer weight norms associated with WCFs, which may help control the complexity term in high-dimensional settings.
\end{itemize}

\subsection{Construction of mask vector}
\label{step1}
Let $\mathcal{I}_{\text{WCFs}}$ be the set of WCFs identified by an external method; the mask vector $\bm{m}$ is defined as:
\begin{equation}
m_j =
\begin{cases}
 1, & \text{if } j \in \mathcal{I}_{\text{WCFs}},\\
 0, & \text{otherwise}.
\end{cases}
\end{equation}
Various methods can be used to determine $\mathcal{I}_{\text{WCFs}}$. In this paper, we propose two approaches using feature importance~\citep{GBM} and structural causal models~\citep{PearlCausality}.

\subsubsection{Feature importance-based approach} 
We use feature importance (FI) based on GBDT as an external method. In GBDT consisting of $M$ decision trees, if the number of internal nodes of tree $b$ is $N_b$ and the improvement of loss such as squared error at internal node $t$ of $b$ is $\hat{i}_{b, t}^2$, then FI $\hat{I}_j^2$ of feature $j$ is calculated by the following equation~\citep{GBM}:
\begin{equation}
 \hat{I}_j^2
 = \frac{1}{M} \sum_{b=1}^M \sum_{t=1}^{N_b}
 \hat{i}_{b,t}^2 \,\mathbb{I}(v_{b,t} = j),
\end{equation}
where $\mathbb{I}(\cdot)$ is an indicator function, and $\mathbb{I}(v_{b, t} = j)$ is $1$ if the feature $v_{b, t}$ used for partitioning at node $t$ of tree $b$ matches $j$, and $0$ otherwise. Note that the criterion for calculating FI is not limited to the improvement of loss. For example, in CatBoost, PredictionValuesChange\footnote{https://catboost.ai/docs/en/concepts/fstr}, which is calculated on the basis of the change of prediction values, is adopted as a default metric.

In the FI-based approach, $\mathcal{I}_{\text{WCFs}}$ is determined by using this FI. Specifically, let $\mathcal{I}_{\text{top-k}}$ be the set of the top $k$ features; then $\mathcal{I}_{\text{WCFs}}$ is defined as its complement ($\mathcal{I}_{\text{WCFs}}=\overline{\mathcal{I}_{\text{top-k}}}$). Based on the above discussion, features with large FI tend to be used repeatedly to form decision boundaries of GBDT models and contribute to loss reduction and prediction changes. Considering that GBDT has been reported to be more robust to weakly informative features than MLP-based models~\citep{why}, weighting variables on the basis of FI is expected to effectively suppress their influence and improve the robustness of the model.

\subsubsection{Causality-based approach} 
We use structural causal models~\citep{PearlCausality} and their model search methods. Specifically, we apply causal discovery algorithms such as PC~\citep{pc} and LiNGAM~\citep{lingam} to the training data and estimate a directed acyclic graph $\mathcal{G}$, which represents causal relationships between variables. If we define $\mathcal{P}_Y$ as the set of variables connected to the target variable $Y$ in the graph $\mathcal{G}$, then $\mathcal{I}_{\text{WCFs}}$ is the complement of $\mathcal{P}_Y$ ($\mathcal{I}_{\text{WCFs}}=\overline{\mathcal{P}_Y}$).

We focus on causality for the following reason. As proved by ~\citet{cennet}, selecting variables that have no conditional independence with respect to the target variable minimizes the conditional entropy $H(Y|\cdot)$ with respect to the target variable $Y$ from the viewpoint of information theory, which is also an underlying theory in machine learning. This means that a necessary and sufficient set of variables can be selected for the target variable. 
The theorem is as following~\citep{cennet}:
\begin{dfn}
In a dataset $\mathcal{D}$, let $X$ and $Y$ be random variables, and $\bm{Z}$ be a set of random variables. If there is no variable set $\bm{Z}$ that makes the partial correlation zero for $X$ and $Y$ in $\mathcal{D}$, and $X$ precedes $Y$ in causal order, then $X$ is said to have a characteristic correlation with $Y$ in $\mathcal{D}$, and $X$ is also called the characteristic correlated variable of $Y$, denoted by $\text{CCV}(Y)$.
\end{dfn}

\begin{thm}\label{Th_entropy}
In a given dataset $\mathcal{D}$ with a discrete random variable set $\bm{V}$, if there is a causal DAG for the set $\bm{V}$, the entropy of $X \in \bm{V}$ subject to the variable set CCVs of $X$ (CCV ($X$)), $H(X\,|\,\text{CCV}(X))$, achieves the lower limit of the conditional entropy given any set $\bm{S}$ such that $\text{CCV}(X) \subseteq \bm{S} \subseteq \bm{V}\backslash X$ and $X$ is not an ancestor of $\bm{S}$. That is,
\begin{equation}
\text{min} \, H(X\,|\,\bm{S}) = H(X\,|\,\text{CCV}(X)).
\label{CCV_entropy}
\end{equation}
\end{thm}
Therefore, it is information-theoretically motivated to penalize variables that are not selected here, and we also adopt this idea in our method. Empirically, our preliminary experiments show an empirical advantage over selection by correlation coefficient (see Appendix~\ref{sup_corr}).

\section{Experiments}
\label{sec-exp}
In this chapter, we experimentally evaluate the effectiveness of VESPER as follows. First, we use TabM~\citep{tabm}, which has performed highly among TDL models in recent benchmarks, as a baseline, and examine how much the prediction performance is changed by introducing VESPER to it. As an external method of VESPER, we use FI and causal discovery described in Sec.~\ref{step1}. We use 46 datasets, which are the same as those used in TabM experiments. In addition, we also evaluate some important practical conditions. The details are summarized in the following Research Questions (RQs). 

\begin{itemize}
\item \textbf{RQ1:} Do MLP-based tabular models that incorporate VESPER outperform original models?
\item \textbf{RQ2:} How do different methods of constructing the mask vector $\bm{m}$ affect the performance? 
\item \textbf{RQ3:} In what situations is VESPER particularly effective?
\item \textbf{RQ4:} Does VESPER offer better predictive performance than feature selection?
\end{itemize}

\subsection{Experimental setup}
\label{sec-setup}
The main protocol is summarized below, and other details are supplemented in Appendix~\ref{appendix_exp_setup}.

\subsubsection{Datasets} 
Table~\ref{tb-dataset} shows the details of 46 datasets used in this experiment. 
These datasets and preprocessing scripts are publicly available\footnote{https://github.com/yandex-research/tabm/tree/main/paper\label{ft-tabm}}.
Since the eight datasets in TabReD~\citep{tabred} are split in chronological order, distribution shift may occur between training data and test data over time. This benchmark is intended to evaluate prediction performance in real-world scenarios more effectively than random splitting.

\begin{table*}[t]
\centering
\small
\caption{Summary of the datasets used in our experiments. For a fair comparison, we follow the TabM~\citep{tabm} protocol. In particular, TabReD reflects a real-world setting, has many features, and is split in chronological order.}
\label{tb-dataset}
\setlength{\tabcolsep}{4.5pt}
\begin{tabular}{lrrrrrrr}
\toprule
Source & \#Datasets & \multicolumn{3}{c}{Train size} & \multicolumn{3}{c}{\#Features} \\
\cmidrule(lr){3-5}\cmidrule(lr){6-8}
 & & Min. & Mean & Max. & Min. & Mean & Max. \\
\midrule
Grinsztajn22 & 28 & 1,800  & 15,953  & 50,000  & 3   & 58  & 613 \\
TabR         & 10 & 6,400  & 139,913 & 723,412 & 8   & 34  & 136 \\
TabReD       & 8  & 18,847 & 174,180 & 279,415 & 103 & 376 & 986 \\
\bottomrule
\end{tabular}
\end{table*}

\subsubsection{Baselines} 
We implemented the VESPER-DL-models with TabM architecture\textsuperscript{\ref{ft-tabm}} and compared it with GBDTs (XGBoost~\citep{xgboost}, LightGBM~\citep{lightgbm}, CatBoost~\citep{catboost}) and TDL models (MLP, FT-T~\citep{ft-transformer}, TabR~\citep{tabr}). 
Since we adopted the exact same experimental protocol as TabM, we refer to the scores reported in the TabM paper for the performance of models without VESPER in the standard setting. 

\subsubsection{Implementation details} 
All training settings, including optimization methods and hyperparameter optimization via Optuna~\citep{optuna}, were based on the TabM paper. 
Table~\ref{tb-hpo} shows the hyperparameter search spaces.
For the FI-based method, the top $k$ features were considered important. 
$k$ was searched by Optuna in the range of $k \in \{1, 2, \dots, 5\}$. 
The parameter $\lambda_V$, which controls the regularization of VESPER, was tuned in the range of LogUniform [1e-4, 1e-1]. 

\begin{table}[t]
  \centering
  \small
  \caption{Hyperparameter search space used in the experiments.}
  \label{tb-hpo}
  \begin{tabular}{@{}l l@{}}
    \toprule
    Parameter & Distribution or Value \\
    \midrule
    \# ensemble members & 32 \\
    \# layers & UniformInt[1, 5] \\
    Width (hidden size) & UniformInt[64, 1024] \\
    Dropout rate & \{0.0, Uniform[0.0, 0.5]\} \\
    Learning rate & LogUniform[1e-4, 5e-3] \\
    Weight decay & \{0, LogUniform[1e-4, 1e-1]\} \\
    \midrule
    $\lambda_V$ & LogUniform[1e-4, 1e-1]\\
    $k$ (only FI-based) & UniformInt[1, 5]\\
    \midrule
    \# Tuning iterations & 50 or 100 \\
    \bottomrule
  \end{tabular}

\end{table}

As for external methods, we used CatBoost's FI (PredictionValuesChange) as an FI-based approach, and LiNGAM~\citep{lingam} for regression tasks and the PC algorithm~\citep{pc} for classification tasks as causality-based approaches. 
We used the gCastle implementation\footnote{https://pypi.org/project/gcastle/} for both methods and primarily used default settings of the tools. To prevent data leakage, the mask construction by external methods was performed only on the basis of the training data of each dataset.

All experiments were performed on a machine with an Intel Xeon W-2145 CPU (256GB RAM) and an NVIDIA GeForce RTX 2080 Ti GPU.

\subsubsection{Evaluation protocol} 
We first trained the model 15 times with different seeds by using the hyperparameters tuned by Optuna. Then, we divided the trained models into three groups and created ensemble models via model averaging. Each method was evaluated by using the average performance of these three ensemble models. We used Root Mean Squared Error (RMSE) for regression tasks, ROC-AUC for classification tasks on TabReD data, and Accuracy for other datasets. 

The Win/Tie/Loss reported in this paper is based on the same comparison protocol as the TabM paper. The decision is made using the average score and standard deviation of the two methods for each dataset. When a larger index indicates better performance, Method A wins when it has a higher average score than Method B and the difference is larger than the standard deviation of Method A. Conversely, when the same condition is satisfied for Method B, Method B wins. If neither condition is satisfied, it is considered a tie (draw). For metrics where a smaller index indicates better performance, the same rule is applied by reversing the signs.

\subsection{Overall performance on 46 datasets (RQ1)}
\label{sec-46res}
\subsubsection{Comparison with baselines} 
Fig.~\ref{fig-rank} shows the average rank of each model across 46 datasets (see Appendix~\ref{sup_46res} for detailed results). 
VESPER achieved the lowest average rank among the compared methods under our evaluation protocol. Directly comparing the VESPER implementation model with TabM showed that the VESPER(FI) achieved 25 wins, 17 ties, and 4 losses, while the VESPER(causality) achieved 23 wins, 20 ties, and 3 losses, which were both statistically significant improvements (Wilcoxon signed-rank test, $p < 0.05$). These results suggest that VESPER can enhance performance on a wide range of tasks while minimizing the risk of performance degradation. 
In addition, although weight decay and dropout are applied to TabM by default, VESPER improved performance further. 
This suggests that VESPER suppresses overfitting from a different perspective than these regularization methods and can be used in combination with them effectively.

In terms of computational cost, VESPER introduces only a modest overhead. 
On the Sberbank dataset, the training time per epoch by VESPER is about 4-5\% higher than that of the original model, and the computation time of the external model is only about 3\% of the time required to train the TDL model (see Appendix~\ref{computation_time} for detailed measurements).

\begin{figure*}[!t]
\centering
\includegraphics[width=0.8\linewidth]{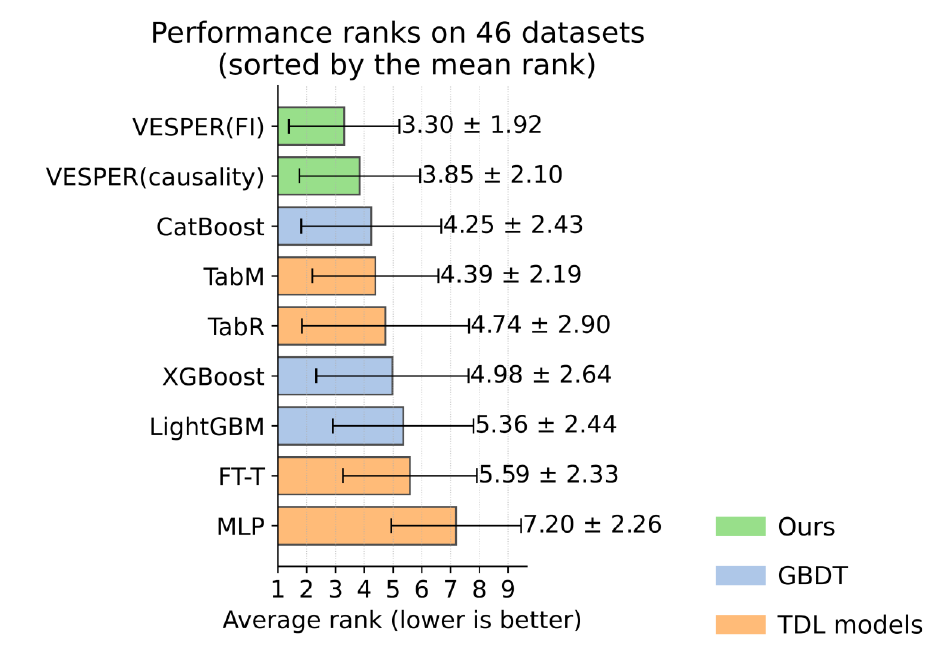}
\caption{Task performance across 46 datasets (lower is better). Compared with the baselines, including GBDTs and TDL models, VESPER achieved the lowest average rank under our evaluation protocol. }
\label{fig-rank}
\end{figure*}

\subsubsection{Empirical analysis of overfitting reduction} 
VESPER improved performance more on datasets with many features than on datasets with few features. As shown in Table~\ref{tb-Dimensionality}, on datasets with fewer than 30 features, VESPER achieved 11 wins, 14 ties, and 3 losses, resulting in a win rate of 0.39. In contrast, on datasets with more than 30 features, VESPER achieved 14 wins, 3 ties, and 1 loss, resulting in a win rate of 0.78. In general, high-dimensional tabular datasets contain various variables, which increases the possibility of there being many variables that are weakly related to the target variable. The remarkable performance improvement on such high-dimensional datasets suggests that VESPER encourages models to focus on important features and mitigates the effects of potentially noisy features. We also analyzed the training and test errors in TabReD and found that VESPER reduced the test error while increasing the training error. This behavior is consistent with the possibility that VESPER mitigates overfitting by controlling model complexity through variable-specific regularization.

\begin{table}[t]
\centering
\small
\caption {Winning ratio of VESPER against TabM depending on the number of features. VESPER has a higher winning ratio for datasets with more than 30 features.}
\label{tb-Dimensionality}
\begin{tabular}{cccccc}
\toprule
\#Features & Win & Tie & Lose & \begin{tabular}[c]{@{}c@{}}Win\\ Rate\end{tabular} & \begin{tabular}[c]{@{}c@{}}Win/Tie\\ Rate\end{tabular} \\
\midrule
$\leq 30$ & 11 & 14 & 3 & 0.39 & 0.89 \\
$> 30$ & 14 & 3 & 1 & 0.78 & 0.94 \\
\midrule
Overall & 25 & 17 & 4 & 0.54 & 0.91 \\
\bottomrule
\end{tabular}
\end{table}

\subsubsection{Performance on other models}
\label{othermodel}
To investigate whether VESPER works effectively for TDL models other than TabM, we applied VESPER(causality) to MLP and ResNet and evaluated them on the TabReD benchmark. We used the official implementations of TabM\textsuperscript{\ref{ft-tabm}} for MLP and TabReD\footnote{https://github.com/yandex-research/tabred/} for ResNet, and additionally implemented the regularization term by VESPER. Table~\ref{tb-othermodel} shows the results of this experiment. Compared to their respective baselines, MLP+VESPER achieved 5 wins, 1 tie, and 2 losses, while ResNet+VESPER achieved 6 wins, 2 ties, and 0 losses. Furthermore, TabM+VESPER(causality) achieved 7 wins, 1 tie, and 0 losses against its baseline. These results suggest that VESPER is effective across different MLP-based backbones.

\begin{table}[t]
\centering
\small
\caption{Performance comparison between VESPER and original models on TabReD datasets across three MLP-based architectures.}
\label{tb-othermodel}
\begin{tabular}{lccc}
\toprule
 & Win & Tie & Loss \\
\midrule
MLP+VESPER (vs MLP) & 5 & 1 & 2 \\
ResNet+VESPER (vs ResNet) & 6 & 2 & 0 \\
TabM+VESPER (vs TabM) & 7 & 1 & 0 \\
\bottomrule
\end{tabular}
\end{table}

\subsection {Effect of mask construction methods on performance (RQ2)}
\label{extmodel}
\subsubsection{FI vs. causality} 
\begin{figure*}[!t]
\centering
\includegraphics[width=0.8\linewidth]{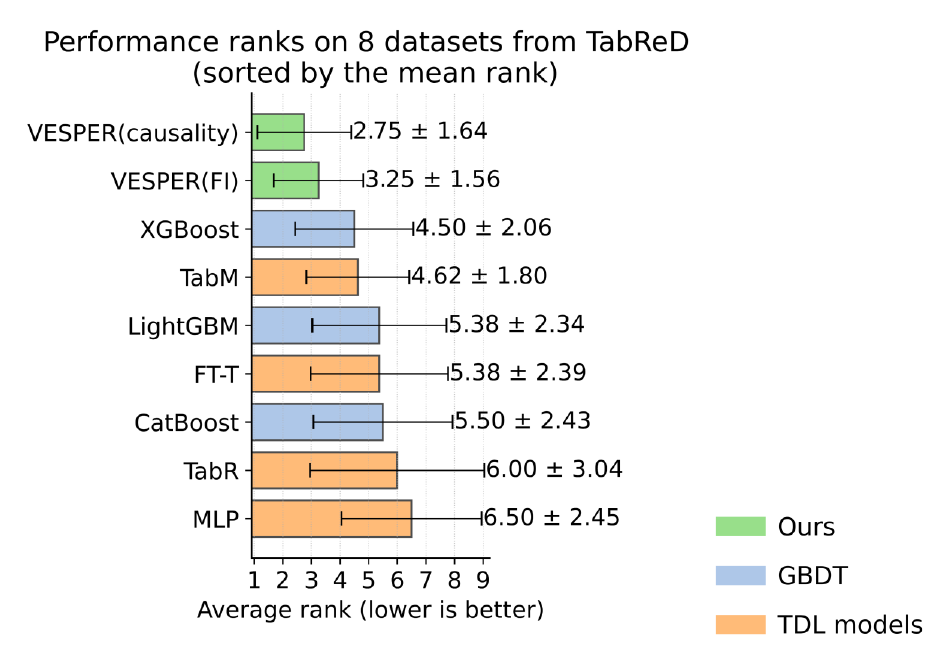}
\caption{Task performance on the TabReD datasets (lower is better). The causality-based VESPER performed the best on the TabReD datasets, which are partitioned chronologically to reflect real-world scenarios.}
\label{fig-rank2}
\end{figure*}

\begin{figure*}[!t]
\centering
\includegraphics[width=0.8\linewidth]{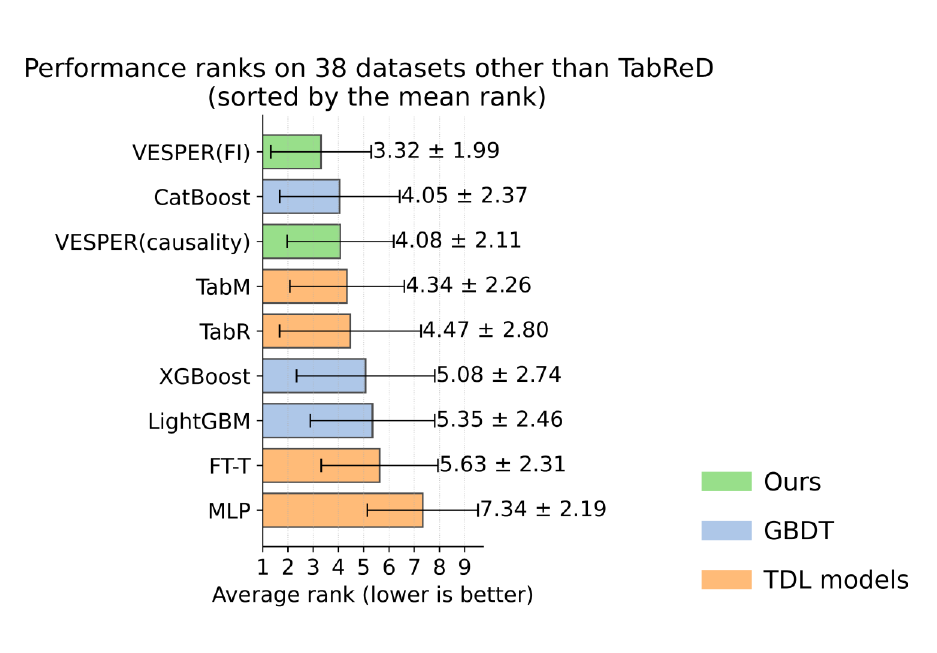}
\caption{Task performance on the remaining 38 datasets (lower is better).  The FI-based VESPER was dominant on these datasets, most of which were split under the i.i.d. assumption.}
\label{fig-rank3}
\end{figure*}

Fig.~\ref{fig-rank2} presents the results on the TabReD datasets, whereas Fig.~\ref{fig-rank3} presents the results on the remaining 38 datasets excluding TabReD.
As shown in Fig.~\ref{fig-rank3}, the FI-based approach performed better on the datasets other than TabReD.  
Conversely, Fig.~\ref{fig-rank2} shows that the causality-based approach performed better on the TabReD datasets, which reflect realistic scenarios where temporal information is preserved and future data is not used for training.
In the case of randomly split data, drifting time changes of various features that frequently occur in real data should be smoothed, and the i.i.d. characteristics should be strong. In such cases, the FI-based method, which relies on GBDTs optimized under the i.i.d. assumption, is expected to perform well. In contrast, in realistic time-series splits where distributional drifts may occur, the causality-based method tends to be more effective than the FI-based method. Since similar variables are excluded by the selection criterion of the minimum variable that minimizes the conditional entropy, the causality-based method can retain more robust diversity for predicting the target variable than the FI-based method, which leads to more generalizable feature selection. This argument is consistent with existing studies~\citep{causal-reg,castle} in recognizing the problem for introducing causality in TDL. On the basis of the above results and considerations, we recommend using causality-based VESPER for realistic time-ordered split settings, such as TabReD.

\subsubsection{Internal vs. external} 
We also validated the use of an external method instead of internal model statistics. We designed this comparison to evaluate our approach against the paradigm of adaptive regularization methods, such as Adaptive Lasso~\citep{adaptivelasso}, which determine regularization strength on the basis of internal model statistics. Specifically, we compared the performance of VESPER(int), which constructs $\bm{m}$ on the basis of the $L_2$ norms of the first-layer weights in the trained TabM, and VESPER(causality), which constructs $\bm{m}$ via an external method. On the TabReD benchmark, VESPER(causality) outperformed VESPER(int) with 4 wins, 1 loss, and 3 ties (the three tied tasks resulted in identical $\bm{m}$). Importantly, while VESPER(causality) did not deteriorate from the original TabM, VESPER(int) sometimes did. These results suggest that the regularization guided by the external method, which incorporates different learning strategies, is more effective than regularization based on internal statistics.

\subsection{Empirical robustness evaluation (RQ3)}
\label{exp-robust}
In this section, we examine the performance of VESPER in overfitting-prone settings, such as when training data are limited or when noise features are appended to the original data.

\subsubsection{Limited training data} 
We evaluate VESPER in a practical scenario where training data are limited. For each task of TabReD benchmark, we compare the performance of TabM and VESPER(causality) by limiting the number of training data to 1,000, keeping all other hyperparameters identical to the full-data experiment. As a result, we found that the average relative performance improvement in this setting is 2.46 times larger than that in the full-data setting. 
Here, relative performance improvement is calculated as follows.
Let $M_{\text{base}}$ and $M_{\text{VESPER}}$ denote the evaluation metrics of the baseline model and VESPER, respectively. 
For each dataset, the relative improvement is defined as $\Delta = (M_{\text{base}} - M_{\text{VESPER}}) / M_{\text{base}} \times 100$ for RMSE and $\Delta = (M_{\text{VESPER}} - M_{\text{base}}) / M_{\text{base}} \times 100$ for ROC-AUC, so that positive values indicate improvement in both cases. 
We report the average relative improvement as the mean of $\Delta$ across datasets.

This result suggests that the effect of VESPER tends to be larger when data are limited. As discussed in Sec.~\ref{theory}, the complexity term is proportional to $1/\sqrt{n}$. Therefore, the benefit of weight norm reduction by VESPER becomes larger under limited-data settings, and as a result, the performance is improved.

\subsubsection{Robustness to uninformative features} 
Following ~\citet{why}, we also evaluated VESPER(causality) when uninformative features are appended. In this experiment, we added Gaussian noise generated from the standard normal distribution to each TabReD benchmark dataset, with the number of uninformative features equal to the original features. Results showed that the average relative performance improvement on this benchmark was 1.85 times higher than in the original full-data setting. This result suggests that VESPER suppresses overfitting on uninformative features and improves generalization performance. As described in Sec.~\ref{theory}, VESPER can keep the model complexity low, which leads to mitigating overfitting. 

\subsection{VESPER vs. feature selection (RQ4)}
In this section, we describe additional experiments conducted using TabReD to investigate the differences between VESPER and hard feature selection (Hard-FS). The objective of this experiment was to determine which approach more effectively enhances prediction performance: hard removal, which removes low-importance features from the input, or soft suppression, which retains features while suppressing their influence through regularization.

We used the original TabM as the baseline and employed models trained using Hard-FS and models trained using VESPER as comparison methods. In Hard-FS, we ranked features in accordance with the feature importance estimated by CatBoost and trained the model using only the top $p\%$ of features. We used feature retention rates of $p = 25, 50, 75$ and report the test score for the $p$ value that yields the highest validation score on each dataset.

Table~\ref{tab:fs_vs_vesper} shows the results of this experiment, where VESPER(C) denotes the variant of VESPER that uses the causality-based approach. As shown in the table, VESPER achieves the best performance. Furthermore, on the TabReD benchmark, VESPER did not underperform the original model, whereas Hard-FS sometimes did. In addition, since Hard-FS requires training the model once for each candidate value of $p$, it requires a corresponding amount of computation time. In this study, we tested three patterns—$\{25, 50, 75\}$—as candidates for $p$, so it required three times the computation time of VESPER. Based on these results, VESPER is considered more effective than feature selection for improving prediction performance.

\begin{table}[t]
    \centering
    \small
    \caption{Performance comparison between Hard-FS and VESPER. The best result is highlighted in bold.}
    \label{tab:fs_vs_vesper}
    \begin{tabular}{lccccc}
        \toprule
        Dataset & Task type & Original & Hard-FS & VESPER(FI) & VESPER(C) \\
        \midrule
        Sberbank Housing   & Regression     & 0.2428 & 0.2390   & \textbf{0.2382}&0.2389 \\
        Cooking Time       & Regression      & 0.4804 & 0.4802& 0.4803&\textbf{0.4801} \\
        Weather            & Regression      & 1.4675 & 1.4664 & 1.4587&\textbf{1.4554}\\
        Maps Routing       & Regression      & 0.1610 & 0.1610 & 0.1608&\textbf{0.1606} \\
        Delivery ETA       & Regression      & 0.5492 & 0.5486 & 0.5489&\textbf{0.5480}\\
        \midrule
        Ecom Offers        & Classification & 0.5941 & 0.5939 & \textbf{0.5956}&0.5945\\
        Homesite Insurance & Classification & 0.9642 & 0.9635 & 0.9651&\textbf{0.9657} \\
        Homecredit Default & Classification & 0.8607 & 0.8622 & \textbf{0.8624}&0.8607 \\
        \bottomrule
    \end{tabular}
\end{table}
\section{Discussion}
\subsection{Dependence on external models} 
Since our method depends on an external model to generate the regularization mask, the estimation accuracy of the external model can be a bottleneck in principle. The PC algorithm used in our experiments is still considered to have significant limitations in terms of accuracy, and LiNGAM also strongly assumes linear causality, so we cannot expect high estimation accuracy unless it is satisfied in our dataset. Therefore, the causality-based method may not perform sufficiently yet. While we analyzed the difference between FI-based and causality-based approaches, further theoretical and experimental verification of these insights is left for future work.

\subsection{Evaluation benchmarks} 
In our evaluation, we adhere to the experimental setup of TabM~\citep{tabm}, which performs superiorly in TDL, to ensure fairness in comparison. Although there are benchmarks such as TabArena~\citep{tabarena}, which mainly focus on i.i.d. settings, our evaluation dataset covers time-series partitioned datasets, which are important for real-world applications. Considering these aspects, we adopt this experimental setup as a suitable evaluation protocol.

\subsection{Applicability to other architectures} 
In this study, we primarily evaluate VESPER on MLP-based models because they have performed highly competitively on recent benchmarks. 
However, our framework is designed to be applicable to other models in principle.

\section{Conclusion}
In this paper, we proposed \textbf{V}ariabl\textbf{e}-\textbf{Spe}cific \textbf{R}egularization (VESPER), a framework for enhancing predictive performance in tabular deep learning (TDL). VESPER adaptively trains models with a regularization term related to variables selected by external models such as GBDTs and causal models, incorporating other learning strategies into the TDL models unlike most adaptive regularization methods using internal model statistics. In the experiments on 46 diverse benchmark datasets, the VESPER-DL-models showed statistically significant superiority over the baselines. In addition, VESPER is particularly effective in difficult situations such as high-dimensional and small-sample-size data. 
We also found that VESPER offers better predictive performance than hard feature selection and that the causality-based approach tends to show better results on time-series partitioned real-world benchmarks.
Overall, VESPER is expected to be widely utilized in practical applications.

\begin{appendices}
\section{Methodology}
\subsection{Why L2 regularization?} 
In this study, we use the squared $L_2$ norm as the regularization term. This is because, unlike $L_1$ regularization, which tends to make many weights sparse, $L_2$ regularization smoothly reduces the effect of parameters associated with less relevant features. This effectively reduces the influence of noise without completely discarding features that may contain weak but useful information.

\subsection{Hard mask vs. soft mask for VESPER} 
VESPER imposes a hard penalty by using a binary mask vector $\bm{m} \in \{0, 1\}^d$. The advantages of using a hard penalty are that it is clear which features are to be suppressed, making the method easy to interpret, and that it is simple with fewer hyperparameters to tune. However, it is also possible to use a soft penalty, which continuously changes the penalty intensity in accordance with the importance score.

\subsection{Complementarity with other regularization methods} 
The proposed method can be used with conventional regularization methods such as Dropout~\citep{dropout} and Weight Decay~\citep{wd}. Dropout regularizes the activation values themselves by probabilistically deactivating neurons in the hidden layers, and Weight Decay imposes a uniform penalty on the parameters of the whole network. On the other hand, VESPER imposes a selective penalty only on the first-layer parameters $\boldsymbol{W}^{(1)}$. Since these methods have different purposes, they are expected to work complementarily.

\subsection{Measured computation time}
\label{computation_time}
We compared the training time of TabM~\citep{tabm} and VESPER by using the Sberbank housing dataset (\#Train= 18,847,\#Features=392) included in TabReD~\citep{tabred}. Regarding neural network training, the average time per epoch is about 0.66 seconds for TabM and 0.69 seconds for VESPER, an increase of about 4.55\%. This increase can be attributed to the introduction of the proposed regularization term. The computation time of the external method, which is executed only once before training the NN, is about 9.35 seconds for CatBoost~\citep{catboost} and 49.12 seconds for LiNGAM~\citep{lingam}. The total training time of VESPER, including hyperparameter tuning by Optuna, is about 1,948 seconds; thus, the computation costs of CatBoost and LiNGAM account for about 0.46\% and 2.52\% of the total budget, respectively. In addition, since the proposed method does not change the model architecture, the computation cost during inference does not increase.

\subsection{Mask Construction Based on Linear Correlation Coefficients}
\label{sup_corr}
We conducted preliminary experiments on six datasets (California, House16H, Diamond, Sberbank, Cooking Time, Weather) to evaluate the effectiveness of mask construction using linear correlation coefficients.
Specifically, we constructed masks by (i) selecting important variables on the basis of linear correlation coefficients and (ii) selecting important variables on the basis of LiNGAM, and compared TabM and VESPER. In the variable selection based on linear correlation coefficients, we selected the same number of variables as those selected by LiNGAM in descending order of the correlation coefficient. For both methods, the hyperparameters and evaluation protocols were the same as in the main experiment. As a result, we found that VESPER based on linear correlation coefficients had 2 wins, 2 losses, and 2 ties against the original model, while the LiNGAM-based method had 4 wins, 0 losses, and 2 ties. From the results of these preliminary experiments, we consider that the variable selection based on the causality-based approach is more effective than that based on linear correlation coefficients.

\section{Experimental Setup}
\label{appendix_exp_setup}

\subsection{Implementation details}
The AdamW optimizer~\citep{adamw} was used to optimize the neural network using the cross-entropy function for classification tasks and the mean squared error for regression tasks. Optuna~\citep{optuna} was used to search for hyperparameters such as the number of layers, hidden size, and learning rate. VESPER was added to the official TabM implementation\footnote{\url{https://github.com/yandex-research/tabm}} for training and evaluation. The only difference from the official implementation is the addition of the proposed regularization term; no other changes were made.

CatBoostRegressor and CatBoostClassifier were used for regression and classification tasks, respectively. By using the FI (PredictionValuesChange)\footnote{\url{https://catboost.ai/docs/en/features/feature-importances-calculation}} of the model trained with default settings, the top $k$ features were set as important features to construct a mask vector. We searched for $k$ using Optuna in the range of $k \in \{1, 2, \dots, 5\}$.

As a causality-based approach, we used ICALiNGAM from gcastle\footnote{\url{https://pypi.org/project/gcastle/}} as an implementation of LiNGAM for regression tasks, adopting the default settings of the tool. Since LiNGAM tends to be computationally expensive, we preselected features only on the basis of the training data before applying it. Specifically, we calculated the Pearson correlation coefficient between each feature and the target variable and selected the top 100 features in descending order. This preselection was performed only on the basis of the training data of each dataset, and test data was not used. We applied LiNGAM to the set of features after preselection and extracted the features corresponding to the parents of the target variable from the estimated directed graph. Then, we constructed a mask vector in accordance with the definition in this paper.

For classification tasks, we used gCastle's PC as an implementation of the PC algorithm~\citep{pc}. We basically adopted the default settings of the tool, except for using g2 for the conditional independence test (ci\_test). Similarly, we performed preprocessing for the PC algorithm only on the basis of the training data. Specifically, 1,000 samples were extracted from the training data of each dataset. Numerical variables were binarized by using the average of the extracted training samples. Categorical variables were used as discrete variables. The features were narrowed down in advance on the basis of the mutual information with the target variable. Basically, the top 30 features were selected, but for datasets exceeding computation time constraints, the features were narrowed down to a smaller number. Then, the PC algorithm was applied to the selected feature set, and the mask vector was constructed on the basis of the feature set corresponding to the parents of the target variable.

These external methods were executed by using only the training data to strictly avoid data leakage. For importance estimation by the external methods, the input features were processed with the same preprocessing as used in the model training. Therefore, each dimension of the categorical variables after one-hot encoding was treated as an individual feature, and the VESPER mask was constructed in the same dimensional units.

\subsection{Hyperparameter information searched by Optuna}
For the FI-based method, the top $k$ features were considered important. 
$k$ was searched by Optuna in the range of $k \in \{1, 2, \dots, 5\}$. 
The parameter $\lambda_V$, which controls the regularization of VESPER, was tuned in the range of LogUniform [1e-4, 1e-1]. 
Other parameters were the same as in TabM, and the number of layers, hidden layer dimension, dropout rate, and learning rate were tuned. 
Tables~\ref{mlp_hpo} and \ref{res_hpo} show the hyperparameter search spaces.

\begin{table}[t]
\centering
\small
\caption{Hyperparameter search space for MLP with VESPER.}
\label{mlp_hpo}
\begin{tabular}{ll}
\toprule
Parameter & Distribution \\
\midrule
\# layers & UniformInt[1, 6] \\
Width (hidden size) & UniformInt[64, 1024] \\
Dropout rate & \{0.0, Uniform[0.0, 0.5]\} \\
Learning rate & LogUniform[3e-5, 1e-3] \\
Weight decay & \{0, LogUniform[1e-4, 1e-1]\} \\
\midrule
$\lambda_V$ & LogUniform[1e-4, 1e-1]\\
$k$ (only FI-based) & UniformInt[1, 5]\\
\midrule
\# Tuning iterations & 100 \\
\bottomrule
\end{tabular}
\end{table}

\begin{table}[t]
\centering
\small
\caption{Hyperparameter search space for ResNet with VESPER.}
\label{res_hpo}
\begin{tabular}{ll}
\toprule
Parameter & Distribution \\
\midrule
\# layers & UniformInt[1, 4] \\
Width (hidden size) & $\{2^7,2^8,2^9,2^{10},2^{11}\}$ \\
Dropout 1 & Uniform[0.0, 0.5] \\
Dropout 2 & \{0.0, Uniform[0.0, 0.5]\} \\
Learning rate & LogUniform[1e-5,1e-3] \\
Weight decay & LogUniform[1e-6, 1e-3] \\
\midrule
$\lambda_V$ & LogUniform[1e-4, 1e-1]\\
$k$ (only FI-based) & UniformInt[1, 5]\\
\midrule
\# Tuning iterations & 100 \\
\bottomrule
\end{tabular}
\end{table}

\section{Experimental Results}
\subsection{Overall Performance on 46 Datasets}
\label{sup_46res}
Tables~\ref{reg_allres} and \ref{clf_allres}  show the experimental results for the 46 datasets.
When VESPER(FI) is directly compared with TabM, the result is 25 wins, 4 losses, and 17 ties, which is a significant improvement according to the Wilcoxon signed-rank test ($p = 2.09 \times 10^{-5}$). When VESPER(causality) is directly compared with TabM, the result is 23 wins, 3 losses, and 20 ties, which is also a significant improvement according to the Wilcoxon signed-rank test ($p = 0.028 < 0.05$). 

\begin{CJK}{UTF8}{min}
\begin{sidewaystable}[p]
\centering
\caption{Experimental results on regression datasets. VESPER(C) achieved 15 wins, 2 losses, and 11 ties against TabM, whereas VESPER(FI) achieved 16 wins, 1 loss, and 11 ties.}
\label{reg_allres}
\small
\begin{tabular}{lccccccccc}
\toprule
Dataset & XGBoost & CatBoost & LightGBM & MLP & FT-T & TabR & TabM & VESPER(C) & VESPER(FI) \\
\midrule
california & 0.4316 & 0.4265 & 0.4339 & 0.4880 & 0.4515 & {0.3964} & 0.4402 & 0.4268 & {0.4245} \\
house & 3.1644 & 3.1058 & 3.1672 & 3.0706 & 3.0974 & 2.9958 & {2.9906} & 2.9921 & {2.9816} \\
diamond & 0.1363 & 0.1327 & 0.1358 & 0.1362 & 0.1360 & 0.1311 & 0.1307 & {0.1282} & {0.1274} \\
black-friday & {0.6805} & 0.6813 & {0.6795} & 0.6942 & 0.6879 & 0.6883 & 0.6865 & 0.6850 & 0.6886 \\
microsoft & {0.7410} & {0.7406} & 0.7413 & 0.7460 & 0.7422 & 0.7485 & 0.7426 & 0.7419 & 0.7416 \\
analcatdata supreme & 0.0774 & {0.0734} & 0.0767 & 0.0766 & 0.0775 & {0.0759} & 0.0781 & 0.0792 & 0.0779 \\
Mercedes Benz & 8.2092 & {8.1554} & 8.1618 & 8.2682 & 8.1616 & 8.2694 & 8.1965 & 8.1959 & {8.1588} \\
wine quality & {0.6025} & {0.6060} & 0.6122 & 0.6530 & 0.6564 & 0.6197 & 0.6297 & 0.6303 & 0.6295 \\
isolet & 2.7294 & 2.8574 & 2.6903 & 2.0018 & 2.1501 & {1.7627} & {1.8230} & 1.8257 & 1.8243 \\
cpu act & 2.4723 & {2.1092} & 2.2067 & 2.4953 & 2.1494 & 2.2228 & {2.1265} & 2.1605 & 2.1274 \\
Brazilian houses & 0.0535 & 0.0456 & 0.0589 & 0.0440 & {0.0412} & 0.0454 & 0.0413 & 0.0436 & {0.0401} \\
Ailerons & {0.0002} & {0.0002} & {0.0002} & {0.0002} & {0.0002} & {0.0002} & {0.0002} & {0.0002} & {0.0001} \\
MiamiHousing2016 & 0.1434 & {0.1408} & 0.1455 & 0.1574 & 0.1462 & {0.1390} & 0.1471 & 0.1456 & 0.1452 \\
OnlineNewsPopularity & {0.8543} & {0.8527} & 0.8544 & 0.8632 & 0.8603 & 0.8633 & 0.8575 & 0.8585 & 0.8562 \\
elevators & 0.0020 & {0.0019} & 0.0020 & {0.0019} & {0.0018} & 0.0049 & {0.0018} & {0.0018} & {0.0018} \\
fifa & {0.7795} & 0.7817 & {0.7787} & 0.8011 & 0.7888 & 0.7863 & 0.7942 & 0.7904 & 0.7886 \\
house sales & 0.1689 & 0.1667 & 0.1686 & 0.1763 & 0.1659 & {0.1657} & 0.1662 & 0.1661 & {0.1650} \\
medical charges & 0.0825 & 0.0815 & 0.0820 & 0.0814 & 0.0812 & 0.0812 & 0.0812 & {0.0811} & {0.0810} \\
pol & 4.2548 & 3.5505 & 4.1880 & 4.9945 & {2.3718} & 5.5578 & 2.9595 & 2.6356 & {2.5739} \\
superconduct & {10.1413} & 10.2116 & {10.1552} & 10.4118 & 10.3391 & 10.4800 & 10.2300 & 10.2158 & 10.2342 \\
nyc-taxi-green-dec-2016 & 0.3787 & {0.3632} & 0.3684 & 0.3921 & 0.3889 & {0.3380} & 0.3843 & 0.3844 & 0.3844 \\
particulate-matter-ukair-2017 & 0.3640 & 0.3637 & 0.3635 & 0.3729 & 0.3686 & {0.3590} & 0.3665 & 0.3659 & {0.3622} \\
year & 9.0245 & 9.0054 & 9.0128 & 8.8931 & 8.9360 & 8.9132 & 8.8642 & {8.8552} & {8.8508} \\
sberbank-housing & 0.2416 & 0.2473 & 0.2467 & 0.2474 & {0.2367} & 0.2603 & 0.2428 & 0.2389 & {0.2382} \\
maps-routing & 0.1614 & 0.1615 & 0.1616 & 0.1621 & 0.1619 & 0.1622 & 0.1610 & {0.1606} & {0.1608} \\
cooking-time & 0.4821 & 0.4820 & 0.4825 & 0.4822 & 0.4813 & 0.4814 & {0.4802} & {0.4801} & 0.4803 \\
delivery-eta & {0.5463} & {0.5461} & 0.5465 & 0.5478 & 0.5523 & 0.5480 & 0.5492 & 0.5480 & 0.5489 \\
weather & 1.4629 & - & 1.4581 & 1.5111 & 1.4719 & {1.4547} & 1.4675 & {1.4554} & 1.4587 \\
\bottomrule
\end{tabular}
\end{sidewaystable}
\end{CJK}

\begin{CJK}{UTF8}{min}
\begin{sidewaystable}[p]
\centering
\caption{Experimental results on classification datasets. VESPER(C) achieved 8 wins, 1 loss, and 9 ties against TabM, whereas VESPER(FI) achieved 9 wins, 3 losses, and 6 ties.}
\label{clf_allres}
\small
\begin{tabular}{lccccccccc}
\toprule
Dataset & XGBoost & CatBoost & LightGBM & MLP & FT-T & TabR & TabM & VESPER(C) & VESPER(FI) \\
\midrule
churn & 0.8608 & 0.8588 & 0.8600 & 0.8582 & 0.8598 & {0.8620} & 0.8612 & {0.8625} & 0.8603 \\
adult & {0.8723} & {0.8723} & {0.8721} & 0.8559 & 0.8608 & 0.8680 & 0.8583 & 0.8610 & 0.8628 \\
otto & {0.8316} & 0.8268 & {0.8316} & 0.8222 & 0.8221 & 0.8236 & 0.8284 & {0.8308} & 0.8302 \\
higgs-small & 0.7264 & 0.7273 & 0.7263 & 0.7192 & 0.7334 & 0.7257 & {0.7409} & {0.7397} & 0.7384 \\
covtype2 & 0.9713 & 0.9680 & - & 0.9664 & 0.9731 & 0.9745 & 0.9743 & {0.9753} & {0.9766} \\
ecom-offers & 0.5917 & 0.5067 & 0.5758 & {0.5995} & 0.5817 & {0.5977} & 0.5941 & 0.5945 & 0.5956 \\
homesite-insurance & 0.9602 & 0.9609 & 0.9604 & 0.9514 & 0.9633 & 0.9505 & 0.9642 & {0.9657} & {0.9651} \\
homecredit-default & {0.8674} & - & {0.8667} & 0.8566 & 0.8611 & 0.8548 & 0.8607 & 0.8607 & 0.8624 \\
road-safety & {0.8129} & 0.8022 & 0.7996 & 0.7873 & 0.7943 & {0.8441} & 0.7968 & 0.7975 & 0.7977 \\
jannis & 0.7998 & 0.8009 & 0.7968 & 0.7872 & 0.7998 & 0.8023 & 0.8102 & {0.8115} & {0.8128} \\
MiniBooNE & 0.9452 & 0.9459 & 0.9427 & 0.9498 & 0.9486 & {0.9500} & {0.9501} & {0.9501} & 0.9498 \\
bank-marketing & {0.8030} & {0.8056} & 0.8013 & 0.7887 & 0.7951 & 0.8015 & 0.7944 & 0.7945 & 0.7983 \\
KDDCup09 upselling & 0.7950 & 0.8010 & 0.7969 & 0.7806 & 0.7960 & 0.7859 & {0.8054} & {0.8017} & 0.7985 \\
credit & 0.7706 & 0.7752 & 0.7726 & 0.7729 & {0.7767} & 0.7740 & {0.7771} & {0.7767} & 0.7763 \\
kdd ipums la 97-small & {0.8835} & 0.8803 & 0.8802 & {0.8845} & 0.8792 & 0.8819 & 0.8825 & 0.8797 & 0.8799 \\
MagicTelescope & 0.8589 & 0.8588 & 0.8556 & 0.8566 & {0.8643} & {0.8729} & 0.8631 & 0.8631 & 0.8641 \\
wine & 0.8010 & {0.8057} & 0.7929 & 0.7907 & 0.7894 & {0.8055} & 0.7985 & 0.7981 & 0.8029 \\
phoneme & 0.8771 & 0.8897 & 0.8733 & 0.8635 & 0.8795 & 0.8840 & 0.8880 & 0.8906 & 0.8986 \\
\bottomrule
\end{tabular}
\end{sidewaystable}
\end{CJK}

\subsection{Empirical Robustness Evaluation}
The results for RQ3 are summarized in Table~\ref{tb-robust}. 
We should note here that baseline performance in the field of TDL has tended to saturate in recent years, and comparisons involving differences of a fraction of a percent to 1\% have become common.
The results suggest that the proposed method works particularly effectively in cases with little data (Limited column) and under conditions including uninformative features (Noise column), successfully suppressing overfitting.

\begin{table}[t]
\centering
\small
\caption{Relative performance improvement of VESPER.}
\label{tb-robust}
\begin{tabular}{lrrr}
\toprule
Dataset name       & \multicolumn{3}{c}{$\Delta$ improvement (\%)} \\
\cmidrule(lr){2-4}
                   & Original  & Limited  & Noise \\
\midrule
Sberbank Housing   &  1.61  & 1.09  & 2.42 \\
Ecom Offers        &  0.07  & 0.00  & 0.56 \\
Maps Routing       &  0.25  & 1.54  & 0.43 \\
Homesite Insurance &  0.16  & 2.51  & 0.43 \\
Cooking Time       &  0.02  & 0.97  & 0.00 \\
Homecredit Default &  0.00  & 0.00  & 0.88 \\
Delivery ETA       &  0.22  & 0.00  & 0.21 \\
Weather            &  0.82  & 1.56  & 0.81 \\
\midrule
Average            &  0.39  & 0.96  & 0.72 \\
\bottomrule
\end{tabular}
\end{table}

\subsection{Performance on Other Models}
Tables~\ref{tab:mlp} and~\ref{tab:resnet} present the results of applying VESPER to MLP and ResNet.
Compared to their respective baselines, MLP+VESPER achieved 5 wins, 1 tie, and 2 losses, while ResNet+VESPER achieved 6 wins, 2 ties, and 0 losses.

\begin{table}[t]
    \centering
    \small
    \caption{Comparison of performance between MLP and MLP+VESPER(causality) on the TabReD benchmark. Winning scores are in bold.}
    \label{tab:mlp}
    \begin{tabular}{lccc}
        \toprule
        Dataset & Task type & MLP & MLP+VESPER \\
        \midrule
        Sberbank Housing           & Regression     & 0.2474 & \textbf{0.2420} \\
        Cooking Time       & Regression      & 0.4822 & \textbf{0.4809}  \\
        Weather            & Regression      & 1.5111 & \textbf{1.5060}\\
        Maps Routing       & Regression      & 0.1621 & \textbf{0.1618} \\
        Delivery ETA       & Regression      & \textbf{0.5478} & 0.5504 \\
        \midrule
        Ecom Offers        & Classification & \textbf{0.5995} & 0.5974 \\
        Homesite Insurance & Classification & 0.9514 & \textbf{0.9531} \\
        Homecredit Default & Classification & 0.8566 & 0.8571 \\
        \bottomrule
    \end{tabular}
    
\end{table}

\begin{table}[t]
    \centering
    \small
    \caption{Comparison of performance between ResNet and ResNet+VESPER(causality) on the TabReD benchmark. Winning scores are in bold.}
    \label{tab:resnet}
    \begin{tabular}{lccc}
        \toprule
        Dataset & Task type & ResNet & ResNet+VESPER \\
        \midrule
        Sberbank Housing          & Regression      & 0.2743 & \textbf{0.2501} \\
        Cooking Time       & Regression      & 0.4825 & \textbf{0.4813} \\
        Weather            & Regression      & 1.5021 & \textbf{1.4884} \\
        Maps Routing       & Regression      & 0.1625 & \textbf{0.1620} \\
        Delivery ETA       & Regression      & 0.5527 & \textbf{0.5504} \\
        \midrule
        Ecom Offers        & Classification & 0.5998 & 0.5999 \\
        Homesite Insurance & Classification & 0.9469 & \textbf{0.9562} \\
        Homecredit Default & Classification & 0.8493 & 0.8493 \\
        \bottomrule
    \end{tabular}
    
\end{table}

\section{Additional Discussion}
\label{appendix_tabpfn}
We did not include TabPFN~\citep{tabpfn} as a comparison method for the following reasons: 1) TabPFN is a tabular foundation model based on in-context learning. Its premise of inference differs fundamentally from our framework, which focuses on applying VESPER based on external methods to TDL models trained per dataset. 2) TabPFN is designed mainly for small datasets. It is difficult to apply to large datasets, such as those included in this benchmark, due to limitations in computational resources and implementation. Therefore, it is difficult to make a consistent and fair comparison across the entire benchmark. 3) In the review process of TabM\footnote{\url{https://openreview.net/forum?id=Sd4wYYOhmY}}, a comparison with TabPFN was discussed, but it was noted that a fair comparison is difficult due to application limitations, and the results are listed in its appendix. Since this paper uses the same datasets as TabM, we judged that the comparison with TabPFN would overlap with existing validations and excluded it from our comparison.

\end{appendices}
\FloatBarrier
\bibliography{ref_vesper}

\end{document}